\documentclass{article}

\usepackage{arxiv}
\usepackage[utf8]{inputenc}
\usepackage[T1]{fontenc}

\usepackage{amssymb}
\usepackage{graphicx}
\usepackage[round]{natbib}
\usepackage[hidelinks]{hyperref}
\usepackage{url}
\usepackage{microtype}
\DisableLigatures[-]{encoding=T1, family=tt*}
\usepackage{booktabs}
\usepackage{array}
\newcommand{\thead}[1]{\begin{tabular}[b]{@{}c@{}}#1\end{tabular}}
\newcommand{\codesnippet}[2][]{\par\noindent\begin{minipage}{\linewidth}\lstinputlisting[#1]{#2}\end{minipage}\par}
\usepackage{xcolor}
\usepackage{listings}
\usepackage{tikz}
\usetikzlibrary{positioning,fit,arrows.meta,calc,backgrounds,matrix}

\newcommand{\cmn}{\texttt{cinnamon}}

\definecolor{codebg}{gray}{0.955}
\definecolor{codekw}{RGB}{0,72,152}
\definecolor{codecm}{RGB}{56,118,29}
\definecolor{codestr}{RGB}{166,38,64}
\definecolor{codeapi}{RGB}{140,70,0}
\lstdefinestyle{cmn}{language=Python,
  basicstyle=\ttfamily\footnotesize, columns=fullflexible, keepspaces=true,
  backgroundcolor=\color{codebg}, frame=none,
  xleftmargin=4pt, xrightmargin=4pt, aboveskip=6pt, belowskip=4pt, captionpos=b,
  keywordstyle=\color{codekw}\bfseries, commentstyle=\color{codecm}\itshape,
  stringstyle=\color{codestr}, showstringspaces=false,
  emph={Configuration,Param,Registry,RegistrationKey,Namespace,register_class},
  emphstyle=\color{codeapi}}
\lstdefinestyle{shell}{language=bash, basicstyle=\ttfamily\footnotesize,
  columns=fullflexible, keepspaces=true, backgroundcolor=\color{codebg},
  frame=none, xleftmargin=4pt, xrightmargin=4pt, aboveskip=6pt, belowskip=4pt, captionpos=b,
  commentstyle=\color{codecm}\itshape, showstringspaces=false}
\lstdefinestyle{fig}{style=cmn, basicstyle=\ttfamily\fontsize{7}{8.1}\selectfont,
  aboveskip=0pt, belowskip=0pt, xleftmargin=0pt, xrightmargin=0pt}
\newsavebox{\figconfig}\newsavebox{\figreg}\newsavebox{\figcomp}\newsavebox{\figdep}
\newsavebox{\panelA}\newsavebox{\panelB}\newsavebox{\panelC}\newsavebox{\panelD}
\definecolor{accent}{RGB}{160,82,45}
\newlength{\panelheight}\newlength{\panelother}
\newcommand{\setrowheight}[2]{%
  \setlength{\panelheight}{\dimexpr\ht#1+\dp#1\relax}%
  \setlength{\panelother}{\dimexpr\ht#2+\dp#2\relax}%
  \ifdim\panelother>\panelheight\setlength{\panelheight}{\panelother}\fi
  \addtolength{\panelheight}{20pt}}
\newcommand{\figbadge}[1]{\tikz[baseline=(b.base)]\node[circle, fill=accent, text=white,
  font=\sffamily\bfseries\scriptsize, inner sep=0pt, minimum size=10pt] (b) {#1};}
\newcommand{\figpanel}[4]{\begin{minipage}[t][\panelheight][t]{#3}%
  \figbadge{#1}\hspace{5pt}{\small\bfseries #2}\par\vspace{6pt}
  {\centering\usebox{#4}\par}\vfill\end{minipage}}

\definecolor{validc}{RGB}{0,114,178}
\definecolor{invalidc}{RGB}{204,51,17}
\definecolor{boxc}{gray}{0.35}
\tikzset{
  file/.style={draw=boxc, rounded corners=1.5pt, fill=white, align=left,
    font=\ttfamily\scriptsize, inner sep=3pt},
  proj/.style={draw=boxc, rounded corners=3pt, fill=codebg, inner sep=4pt},
  key/.style={draw=validc, thick, rounded corners=2pt, fill=white,
    font=\fontfamily{lmtt}\fontsize{6.5}{7.5}\selectfont, inner sep=2pt, align=center},
  bad/.style={key, draw=invalidc, dashed, text=invalidc},
  child/.style={-{Stealth[length=4pt]}, thick, draw=black!75},
  variant/.style={-{Stealth[length=4pt]}, densely dotted, draw=black!60},
  note/.style={font=\scriptsize\itshape, text=black!70, align=center},
  cell/.style={draw=boxc, rounded corners=1.5pt, fill=white, align=left,
    font=\scriptsize, inner sep=3pt, text width=#1},
  flow/.style={-{Stealth[length=4pt]}, draw=black!70},
  figcard/.style={draw=black!18, line width=0.6pt, rounded corners=4pt, fill=white,
    inner sep=4pt, anchor=north west},
}

\newcommand{\cmnver}{4.0.1}

\definecolor{logodot}{HTML}{E2A13B}
\newlength{\logounit}
\newcommand{\cmnlogo}[1]{\setlength{\logounit}{\dimexpr#1/110\relax}%
  \smash{\begin{tikzpicture}[x=\logounit, y=\logounit, baseline=-36\logounit]
    \draw[accent, line width=11\logounit, line cap=round] (0,0)
      arc[start angle=0, end angle=-180, radius=22\logounit]
      arc[start angle=180, end angle=0, radius=33\logounit]
      arc[start angle=0, end angle=-180, radius=44\logounit]
      arc[start angle=180, end angle=0, radius=55\logounit];
    \fill[logodot] (-22,5) circle[radius=10\logounit];
  \end{tikzpicture}}}

\makeatletter\renewenvironment{table}{\@float{table}}{\end@float}\makeatother
\renewcommand{\shorttitle}{\cmn: Declaring, Checking, and Reusing Configuration Spaces}

\title{\cmnlogo{1.15em}\hspace{0.3em}\textnormal{\cmn}: A Python Library for Declaring, Checking, and Reusing Configuration Spaces in Machine Learning}

\author{Federico Ruggeri\\
  DISI, University of Bologna, Italy\\
  \texttt{federico.ruggeri6@unibo.it}}

\date{}

\begin{document}
\maketitle

\begin{abstract}%
A machine learning study compares many configurations of an experiment, and may build on the models and data loaders of other projects.
In Python configuration libraries, however, a configuration typically describes a single run.
An invalid combination of parameter values may thus be detected only after other runs have completed, and a study that reuses the configuration of another project has to select or declare its alternative values again.
We present \cmn{}, an open-source Python library that declares the configuration space of a study, namely the set of configurations it compares, independently of the Python classes implementing its experiments, which we call components.
A typed configuration declares each parameter with its default value, range, description, and alternative values, as well as the conditions between parameters.
A registration binds each configuration to its component through a key, and other configurations, including those of other projects, depend on it by naming this key.
Before constructing any component, \cmn{} follows these dependencies, derives every combination of alternative values, and rejects each combination that violates a range or a condition, reporting the reason.
\cmn{} is available under the MIT license at \url{https://github.com/nlp-unibo/cinnamon}.
\end{abstract}


\section{Introduction}

A machine learning study typically compares many configurations of an experiment, such as a model with different dropout rates and numbers of attention heads, and may build on the models and data loaders of other projects.
Describing these configurations precisely matters for reproducibility.
\citet{raff2019step} attempted to reproduce 255 papers without using their authors' code, and found that specifying hyperparameters correlated significantly with reproduction, while the availability of code did not.
Similarly, \citet{JMLR:v22:20-303} list the under-specification of the model or training procedure among the reasons why results are difficult to reproduce.
In code, however, parameters are often spread across constructor defaults, scripts, and command-line arguments, a cost that \citet{NIPS2015_86df7dcf} describe as configuration debt.

Python configuration libraries gather these parameters in one place.
Hydra composes hierarchical configuration files~\citep{Yadan2019Hydra}, Fiddle represents configurations as graphs of object constructions~\citep{fiddle}, and Gin, jsonargparse, and Confection bind values to the parameters of functions and constructors~\citep{gin-config,villegas2021jsonargparse,confection}.
In these libraries, a configuration describes a single run.
Two needs of a study are therefore covered only in part.

First, a study needs to declare which values it compares, and which of their combinations are valid.
Hydra and Fiddle define a sweep over alternative values apart from the parameters that it varies, whereas Gin, jsonargparse, and Confection leave the enumeration of these values to user code.
Neither Hydra nor Fiddle offers a declaration for \emph{conditions} relating parameters, such as a hidden size divisible by the number of attention heads.
An invalid combination may thus be detected only when its run starts, after other runs have completed, or not at all (Section~\ref{sec:comparison}).
Conversely, ConfigSpace~\citep{lindauer2019boah}, a library for hyperparameter optimization, declares ranges and forbidden combinations of values, but does not bind them to the classes that receive these values.

Second, a study needs to reuse the configurations of other projects.
Scientific research builds on existing literature, which in computer science also translates into code reuse, as when a study extends a published model or compares its own model with it.
Running published code as its authors intended requires their configuration, and comparing with it fairly may require the alternative values that they considered.
The libraries above can refer to an external configuration through a file, an imported function, or a registered function.
However, this reference provides the values of one run.
The study has to select or declare again the alternative values that the external project compares, and to adapt them to its own configuration (Section~\ref{sec:comparison}).

We present \cmn{},\footnote{\url{https://github.com/nlp-unibo/cinnamon}. \cmn{} depends only on Pydantic and NetworkX, has been released on PyPI as \texttt{cinnamon-core} since 2023, and its version \cmnver{} is documented and tested on Python 3.10 to 3.14.} a Python library that addresses both needs.
In \cmn{}, a configuration is a Python class, so a study needs no separate configuration files, whereas Hydra, Gin, jsonargparse, and Confection typically read YAML files or files in a format of their own.
A configuration declares a set of runs instead of a single one: each parameter holds its default value, its range, and its alternative values, and conditions state which combinations are valid.
Following its use in hyperparameter optimization~\citep{JMLR:v23:21-0888}, we call this set a \emph{configuration space}.
Each configuration is identified by a \emph{registration key}, and any other configuration, including those of other projects, uses it by naming this key.
The alternative values and the conditions follow the key, so the study does not declare them again.
\cmn{} then checks every combination before running any of them, and reports each invalid one with the reason for its rejection.

Section~\ref{sec:design} introduces the concepts of \cmn{} through an example, Section~\ref{sec:comparison} compares it with the libraries above on both needs, and Section~\ref{sec:discussion} discusses its limitations.

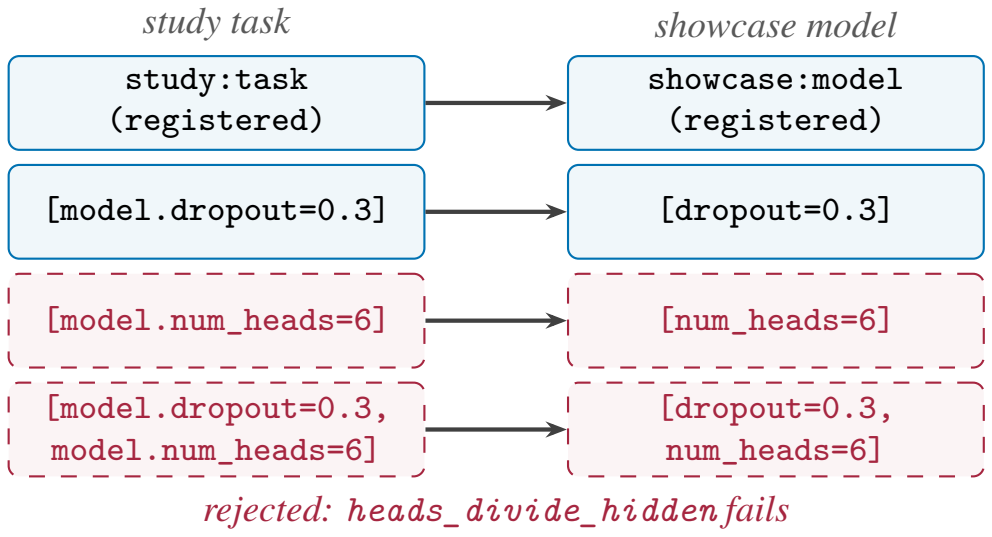
\begin{figure}[t]
\centering
\begin{lrbox}{\figconfig}\begin{minipage}{6.8cm}
\begin{lstlisting}[style=fig]
# showcase/configurations/pipeline.py
class ModelConfig(Configuration):
    hidden_size: int = Param(64, ge=1)
    num_heads: int = Param(8, ge=1, variants=[6])
    dropout: float = Param(
        0.1, ge=0, lt=1, variants=[0.3])

    @condition
    def heads_divide_hidden(self) -> bool:
        return (self.hidden_size
                % self.num_heads == 0)

# showcase/components.py
class Model:
    def __init__(self, hidden_size,
                 num_heads, dropout): ...
\end{lstlisting}
\end{minipage}\end{lrbox}%
\begin{lrbox}{\figreg}\begin{minipage}{6.75cm}
\begin{lstlisting}[style=fig]
# showcase/configurations/pipeline.py
NAMESPACE = Namespace("showcase")
LOADER = NAMESPACE.key("loader")
MODEL = NAMESPACE.key("model")

@register_class(key=MODEL,
    component="showcase.components.Model")
class ModelConfig(Configuration): ...
\end{lstlisting}
\end{minipage}\end{lrbox}%
\begin{lrbox}{\figcomp}\begin{minipage}{6.8cm}
\begin{lstlisting}[style=fig]
# study/configurations/tasks.py
@register_class(name="task", namespace="study",
    component="showcase.components.Task", ...)
class StudyTaskConfig(Configuration):
    loader: RegistrationKey = Param(
        RegistrationKey("loader",
                        namespace="showcase"))
    model: RegistrationKey = Param(
        RegistrationKey("model",
                        namespace="showcase"))
    epochs: int = Param(5, ge=1)
\end{lstlisting}
\end{minipage}\end{lrbox}%
\sbox{\panelA}{\setlength{\fboxsep}{4pt}\colorbox{codebg}{\usebox{\figconfig}}}%
\sbox{\panelB}{\begin{tikzpicture}[
    tcell/.style={font=\fontfamily{lmtt}\fontsize{6}{7.2}\selectfont, draw=black!55,
      fill=white, anchor=west, inner sep=2pt, minimum height=0.4cm, text width=#1},
    thdr/.style={font=\fontsize{6.5}{7.5}\selectfont\itshape, text=black!65,
      inner sep=1pt, anchor=south west, align=left},
  ]
  \node[anchor=north west, fill=codebg, inner sep=4pt] (code) at (0,0) {\usebox{\figreg}};
  \foreach \k/\cfg/\cmp [count=\i] in {showcase:loader/LoaderConfig/DataLoader, showcase:model/ModelConfig/Model, study:task/StudyTaskConfig/Task} {
    \node[tcell=1.75cm] (k\i) at ($(code.south west)+(0,-0.75-0.4*\i)$) {\k};
    \node[tcell=1.75cm] (g\i) at (k\i.east) {\cfg};
    \node[tcell=2.75cm] (p\i) at (g\i.east) {\dots components.\cmp};
  }
  \foreach \n/\t in {k1/{key\\{\fontfamily{lmtt}\fontsize{6}{7}\selectfont namespace:name}}, g1/configuration, p1/component}
    \node[thdr] at (\n.north west) {\t};
\end{tikzpicture}}%
\sbox{\panelC}{\setlength{\fboxsep}{4pt}\colorbox{codebg}{\usebox{\figcomp}}}%
\sbox{\panelD}{\begin{tikzpicture}[
    mono/.style={font=\fontfamily{lmtt}\fontsize{6.5}{7.8}\selectfont},
    vk/.style={mono, draw=validc, fill=validc!6, rounded corners=2pt, align=center,
      minimum width=2.75cm, minimum height=0.62cm, inner sep=2pt},
    rk/.style={vk, draw=codestr, fill=codestr!5, dashed, text=codestr},
    ax/.style={font=\scriptsize\itshape, text=black!65, inner sep=1pt},
  ]
  \node[ax] at (0,0.52) {study task};
  \node[ax] at (3.7,0.52) {showcase model};
  \foreach \s/\t/\m [count=\i] in {
      vk/{study:task\\(registered)}/{showcase:model\\(registered)},
      vk/{[model.dropout=0.3]}/{[dropout=0.3]},
      rk/{[model.num\_heads=6]}/{[num\_heads=6]},
      rk/{[model.dropout=0.3,\\model.num\_heads=6]}/{[dropout=0.3,\\num\_heads=6]}} {
    \node[\s] (t\i) at (0,0.72-0.72*\i) {\t};
    \node[\s] (m\i) at (3.7,0.72-0.72*\i) {\m};
    \draw[child] (t\i.east) -- (m\i.west);
  }
  \node[font=\scriptsize\itshape, text=codestr, align=center, anchor=north, inner sep=1pt]
    at ($(t4.south)!0.5!(m4.south)+(0,-0.08)$)
    {rejected: \texttt{heads\_divide\_hidden} fails};
\end{tikzpicture}}%
\setrowheight{\panelA}{\panelB}%
\sbox{\panelA}{\figpanel{a}{Configuration and component}{7.1cm}{\panelA}}%
\sbox{\panelB}{\figpanel{b}{Registry and registration keys}{7.05cm}{\panelB}}%
\setrowheight{\panelC}{\panelD}%
\sbox{\panelC}{\figpanel{c}{Dependencies on an external project}{7.1cm}{\panelC}}%
\sbox{\panelD}{\figpanel{d}{Dependency resolution}{7.05cm}{\panelD}}%
\begin{tikzpicture}
  \node[figcard] (A) at (0,0) {\usebox{\panelA}};
  \node[figcard] (B) at ($(A.north east)+(0.3,0)$) {\usebox{\panelB}};
  \node[figcard] (C) at ($(A.south west)+(0,-0.3)$) {\usebox{\panelC}};
  \node[figcard] (D) at ($(C.north east)+(0.3,0)$) {\usebox{\panelD}};
\end{tikzpicture}
\caption{Core concepts of \cmn{}, in the example of Appendix~\ref{app:usage}: (a) the \texttt{showcase} project declares the configuration of a model, with alternative values and a condition; (b) a registration stores each configuration under a key; (c) the \texttt{study} project uses the data loader and the model by naming their keys; and (d) resolution derives one study task per model key and rejects those with an invalid model (dashed).
Panels abbreviate Code Snippets~\ref{lst:pipeline} to~\ref{lst:study}.}
\label{fig:overview}
\end{figure}

\section{Core Concepts}
\label{sec:design}

\cmn{} separates what an experiment can be configured with from how it behaves.
A \emph{component} is a Python class that implements behavior, such as a model, and a \emph{configuration} declares the parameters that the constructor of a component receives.
We introduce the concepts of \cmn{} through the example of Figure~\ref{fig:overview}, listed in full in Appendix~\ref{app:usage}.
In this example, a project named \texttt{showcase} offers a data loader and a model, and a second project named \texttt{study} uses both in a task of its own.

\paragraph{Configuration.}
A configuration is a Python class that declares each parameter with a type annotation and a \texttt{Param}, which holds its default value, a range such as \texttt{ge=1}, and an optional description (Figure~\ref{fig:overview}a).
A parameter may also list alternative values, called \emph{variants}, such as \texttt{variants=[0.3]} for the dropout rate.
Conditions relating several parameters are written as \emph{named conditions}, namely methods decorated with \texttt{@condition}, such as \texttt{heads\_divide\_hidden}, which requires the number of heads to divide the hidden size.
Configurations extend the \texttt{BaseModel} class of Pydantic~\citep{pydantic}, which validates default, supplied, and assigned values and rejects undeclared parameters.
The component remains a plain class, and does not import \cmn{} to receive these values.

\paragraph{Registry and registration keys.}
A \emph{registration} stores a configuration in the \emph{registry} under a registration key, together with the import path of its component (Figure~\ref{fig:overview}b).
The key combines a name, such as \texttt{model}, optional tags distinguishing registrations with the same name, and a namespace identifying the project that declares it, namely a directory whose \texttt{configurations} folders hold the scripts declaring its configurations and registrations.
From then on, the key identifies the configuration and its component in other configurations, in scripts, and in the command-line tools.
Since each project has its own namespaces, two projects can use the same name without conflict.

\paragraph{Dependencies.}
A configuration uses another one through a parameter holding its key, which declares a \emph{dependency}.
A parameter may also hold a list or a dictionary of keys.
The key may belong to the same project or to an external one, and is written in the same way in both cases.
In Figure~\ref{fig:overview}c, the study names the keys of the data loader and the model of the showcase project, and declares only the parameter that it adds, namely the number of epochs.
It neither copies the parameters of the model nor imports its configuration.
The only other requirement is to pass the directory of the external project when loading the study (Appendix~\ref{app:project}).
A project can also change the parameters of an external configuration by subclassing it.

\paragraph{Dependency resolution.}
\texttt{Registry.build} runs the registrations of the study and of the external projects that it references, and resolves their keys before constructing any component.
It resolves each dependency before its dependents, regardless of registration order, and rejects cycles.
For each registered configuration, it derives one configuration per combination of values that differs from the defaults, identified by a \emph{derived key} that adds one tag per changed parameter to the registered key, such as \texttt{dropout=0.3} (Appendix~\ref{app:variants}).
Variants follow dependencies on a single key, so the study task derives one key per model key, such as \texttt{model.dropout=0.3}, although the study declares no variants (Figure~\ref{fig:overview}d).
Every combination is then checked against the types, ranges, and conditions of its parameters, and a failing one is returned among the invalid keys with the reason (Appendix~\ref{app:checks}).
In the example, a hidden size of 64 is not divisible by 6 heads, so both six-head models are invalid, and so are the tasks using them.
Resolution also checks that each component exists and accepts the parameters of its configuration, by reading its source and importing it only to confirm an error.

\paragraph{Construction and selection.}
After resolution, \texttt{Registry.instantiate} imports and constructs the component of a valid key with the values of its configuration.
A component with dependencies, such as the task, receives them constructed when its registration sets \texttt{build\_dependencies}.
Otherwise, it receives their keys and decides when to construct them through the registry.
Keys can be searched by their parts or by the values of parameters with variants, including those of dependencies such as \texttt{model.dropout} (Appendix~\ref{app:selection}).
Four command-line tools offer the same workflow without Python code, from checking a project to executing selected keys (Appendix~\ref{app:cli}).

\section{Comparison with Related Software}
\label{sec:comparison}

We compare \cmn{} with Hydra, Fiddle, Gin, jsonargparse, and Confection on the two needs of a study: checking its configurations before the first run, and reusing the configurations of other projects.
For each library, we inspect its documentation and source code, execute snippets, and implement the same pipeline, in which a task uses a data loader and a model (Appendix~\ref{app:frameworks}).\footnote{\url{https://github.com/nlp-unibo/cinnamon-comparisons}}

\paragraph{Checking configurations.}
We inject seven configuration errors into every implementation and record the first stage at which each error fails (Table~\ref{tab:errors}).
In the plain setup, each implementation uses only the declarations that its library offers.
In the hooks setup, it also checks the types, the ranges, and the condition of the \cmn{} configurations in a \emph{validation hook}, namely user code that a library runs on a configuration before constructing any component, such as the \texttt{\_\_post\_init\_\_} method of a dataclass schema in Hydra.

In the plain setup, \cmn{} detects every error while loading, and is the only library that detects the out-of-range value and the violated condition.
Among the other libraries, jsonargparse can also declare ranges, but only in the signatures of components, whereas the components shared by all implementations declare none.
In the hooks setup, every library detects both errors while loading, and Gin, Fiddle, and jsonargparse detect all seven.

\begin{table}[t]
\centering\scriptsize\setlength{\tabcolsep}{4.5pt}
\begin{tabular*}{\linewidth}{@{\extracolsep{\fill}}lccccccc@{}}
\toprule
Library & \thead{Unknown\\parameter} & \thead{Wrong\\type} & \thead{Out of\\range} & \thead{Violated\\condition} & \thead{Unresolved\\reference} & \thead{Unknown parameter\\(extending)} & \thead{Component\\path} \\
\midrule
\cmn{} (ours) & L / L & L / L & L / L & L / L & L / L & L / L & L / L \\
Hydra (YAML) & C & R & -- & -- & L & C & C \\
Hydra (structured) & L / L & L / L & -- / L & -- / L & L / L & L / L & C / C \\
Gin & L / L & R / L & -- / L & -- / L & L / L & L / L & L / L \\
Fiddle & L / L & R / L & -- / L & -- / L & L / L & L / L & L / L \\
jsonargparse & L / L & L / L & -- / L & -- / L & L / L & L / L & L / L \\
Confection & L / L & L / L & -- / L & -- / L & C / C & L / L & L / L \\
\bottomrule
\end{tabular*}
\caption{First failing stage in the plain / hooks setups: loading and resolution (L), construction (C), task execution (R), or none (--). Hydra (YAML) has no hooks setup, since adding schemas to it yields Hydra (structured). The injected errors are an unknown parameter (\texttt{hiden\_size}), a wrong type (batch size \texttt{"sixteen"}), an out-of-range value (dropout 1.5), a violated condition (hidden size 100 with 8 heads), an unresolved reference (a misspelled model), an unknown parameter in an extending configuration, namely one that extends a base configuration (\texttt{epcohs}), and a misspelled component path (\texttt{DataLoder}).}
\label{tab:errors}
\end{table}

\paragraph{Checking combinations.}
The libraries also differ when a sweep includes an out-of-range dropout rate among its alternative values.
\cmn{} rejects the invalid combination while loading and runs the valid one.
With their hooks, Fiddle stops before the first run, without running the valid combination, whereas Hydra detects the error only after completing the first run.
The remaining libraries do not enumerate alternative values.

\paragraph{Reusing external configurations.}
We further let a study use the model configurations of two external projects, which have the same name and offer two values for each of two parameters (Appendix~\ref{app:reuse}).
In \cmn{}, the study names the two keys.
Resolution then derives the four combinations of each model and rejects the two invalid ones, without any further declaration in the study.
In the other libraries, the reference to an external model provides the values of one run.
Hydra can reuse a sweep file of the external project, provided that the study selects it and stores the model where the sweep expects it.
In Fiddle, the study rewrites the parameter paths of the external sweep, and in the remaining libraries, user code enumerates the alternative values.
The two models with the same name are distinguished by the namespace of their key in \cmn{}, by their module in Gin and Fiddle, and by their path in jsonargparse, whereas Hydra uses the first project on its search path and Confection the function registered last.

\paragraph{Source and time.}
Overall, only \cmn{} declares the type, default value, range, description, and variants of a parameter in one declaration, and reports every invalid combination of these values before the first run without additional code.
This check can be added to the other libraries with Pydantic models and a loop over all combinations.
On three pipelines of 3 to 12 components, these extensions need more lines of source than \cmn{}, although the difference decreases with the size of the pipeline.
Except in Hydra, however, these extensions check the combinations faster (Appendices~\ref{app:frameworks} and~\ref{app:cost}).
Appendix~\ref{app:choosing} recommends when to prefer each library.

\section{Limitations}
\label{sec:discussion}

We acknowledge six limitations of \cmn{}.
First, resolution derives and validates every combination of variants before the first run, including those a study never runs.
The time of a sweep over one parameter also grows faster than its number of values.
Producing 1,000 combinations takes 0.8\,s, against 0.2\,s for a Fiddle sweep and 39\,s for Hydra to compose them (Appendix~\ref{app:cost}).
Second, a dependency names a registered key and receives all its variants, so a study that needs only one derived key selects it with a condition or a subclass (Appendix~\ref{app:reuse}).
Third, values passed at construction, such as a size that a component computes from data, override configuration values without validation, since by design they are produced by components rather than declared (Appendix~\ref{app:selection}).
Fourth, resolution does not detect every mismatch between a configuration and its component.
It accepts a missing constructor parameter, which may be passed at construction, and does not check a constructor inherited from another module, whose source it does not read.
Unless \texttt{cmn-check --deep} runs first, these mismatches fail only at construction (Appendix~\ref{app:checks}).
Fifth, loading a project executes its configuration scripts and those of the external projects it uses, which must therefore be trusted.
Lastly, experiment tracking and the command-line overrides, parallel launching, and run directories offered by Hydra are left to other tools.

\section{Conclusion}

We have presented \cmn{}, a Python library in which a configuration declares the set of runs that a study compares, and a registration key identifies this configuration within and across projects.
By following the keys, \cmn{} derives every combination of alternative values and checks it before constructing any component.
Among the compared libraries, only \cmn{} detects both an out-of-range value and a violated condition through its own declarations, and reports every invalid combination of a sweep before the first run while keeping the valid ones.
It is also the only one in which a reference to an external configuration provides its alternative values and conditions together with its default values.
The other libraries provide the same checks through hooks or Pydantic models that the user writes, with more source than \cmn{} but in less time except in Hydra.

\bibliography{references}

\appendix
\raggedbottom
\sloppy

\section{Comparison with Related Software in Detail}
\label{app:frameworks}

\subsection{Pipeline Implementations}

For the comparison of Section~\ref{sec:comparison}, we implement one pipeline with each library, made of three components.
A data loader has a folder and a batch size, and a model has a hidden size, a number of attention heads, and a dropout rate.
A task runs the model over the batches of the loader for a number of epochs.
Every implementation runs a configuration that extends its base configuration and sets the number of epochs in the idiom of its library.
This configuration is a subclass of the task configuration in \cmn{}, a primary config extending another in Hydra, and an included file in Gin.
In Fiddle, it is a function modifying the base configuration, and in jsonargparse and Confection, a second configuration file.
The components are shared by every implementation, carry ordinary type hints, and validate nothing.
Each implementation thus adds only a configuration layer on top of them, and Appendix~\ref{app:usage} lists a similar \cmn{} implementation.
As in the other implementations, the \cmn{} task receives the loader and the model constructed, since its registration sets \texttt{build\_dependencies}.
The configuration layers differ in what the user writes, in what happens before any component is constructed, and in how components are constructed (Table~\ref{tab:frameworks}).

\begin{table}[ht]
\centering\footnotesize
\setlength{\tabcolsep}{4pt}
\begin{tabular}{@{}>{\raggedright\arraybackslash}p{1.9cm}>{\raggedright\arraybackslash}p{4.15cm}>{\raggedright\arraybackslash}p{4.1cm}>{\raggedright\arraybackslash}p{4.15cm}@{}}
\toprule
Library & What the user writes & Before construction & Construction \\
\midrule
\cmn{} (ours) & Configuration classes with types, ranges, and conditions; registrations bind each to a key and a component import path & \texttt{Registry.build}: namespace scan, dependency graph, variant expansion, type and condition checks, comparison with component constructors; valid and invalid keys with reasons & \texttt{Registry.from\_key(key)} imports the component and constructs it after its dependencies \\
\addlinespace
Hydra (YAML) & \texttt{config.yaml} with a defaults list selecting \texttt{loader/default.yaml} and \texttt{model/transformer.yaml}; \texttt{\_target\_} import paths; interpolations such as \texttt{\$\char`\{model\char`\}} & \texttt{@hydra.main} composes the files and command-line overrides into an untyped \texttt{DictConfig} & \texttt{instantiate(cfg.task)} imports each \texttt{\_target\_} and constructs nested objects recursively \\
\addlinespace
Hydra (structured) & The same YAML files, validated against dataclass schemas stored in the \texttt{ConfigStore} & Composition checks field names and types against the schemas & As for Hydra (YAML) \\
\addlinespace
Gin & \texttt{config.gin} bindings such as \texttt{Model.num\_heads = 8} and references such as \texttt{Task.model = @Model()}; components registered as configurables & \texttt{parse\_config\_file} checks configurable and parameter names; values are not type-checked & Calling \texttt{Task()} injects the bound arguments \\
\addlinespace
Fiddle & A Python function returning nested \texttt{fdl.Config(Task, loader=..., model=...)} objects, selected by a command-line flag & Arguments are bound against constructor signatures when each \texttt{fdl.Config} is created & \texttt{fdl.build(config)} constructs the object graph \\
\addlinespace
jsonargparse & \texttt{config.yaml} with \texttt{class\_path} and \texttt{init\_args}; the parser is derived from the \texttt{Task} signature & \texttt{parse\_args} validates values against signature type hints & \texttt{parser.instantiate} constructs the classes \\
\addlinespace
Confection & \texttt{config.cfg} sections referencing registered functions, such as \texttt{@models = "transformer.v1"}; typed function signatures & \texttt{registry.fill(config, validate=True)} checks argument types without calling the functions & \texttt{registry.resolve(config)} calls the registered functions \\
\bottomrule
\end{tabular}
\caption{How each library configures the example pipeline in the tested implementations, without validation hooks. Hydra always runs in its multirun mode, which launches one run per combination of a sweep, and Fiddle through its sweep flag, with more than one run only in the sweep error, a sweep including an out-of-range dropout.}
\label{tab:frameworks}
\end{table}

\subsection{Injected Errors}

Every implementation runs in two setups (Figure~\ref{fig:setups}).
In the plain setup, it uses only the declarations of its library.
These are the types, ranges, and conditions of \cmn{} configurations, the types of the dataclass schemas of Hydra (structured), and the typed signatures of the Confection functions.
Since jsonargparse derives types from component signatures, it sees only the plain type hints of the shared components, while Fiddle reads only the names of their parameters.
In the hooks setup, it also checks the types, the ranges, and the condition of the \cmn{} configurations in the validation hook of its library.
The hook is the \texttt{\_\_post\_init\_\_} method of the schemas in Hydra (structured), a finalize hook in Gin, and a function applied to every configuration of a sweep in Fiddle.
In jsonargparse, it is an argument link, and in Confection, a separate schema.
The hooks of the last four libraries check the same Pydantic models.
\cmn{} needs no hook, since its configurations declare all these checks, and we omit Hydra (YAML), since adding schemas to it yields Hydra (structured).

\begin{figure}[ht]
\centering
\begin{lrbox}{\figconfig}\begin{minipage}{6.5cm}
\begin{lstlisting}[style=fig]
# common/components.py
class Model:
    def __init__(self, hidden_size: int,
                 num_heads: int, dropout: float):
        self.hidden_size = hidden_size
        self.num_heads = num_heads
        self.dropout = dropout
\end{lstlisting}
\end{minipage}\end{lrbox}%
\begin{lrbox}{\figcomp}\begin{minipage}{6.6cm}
\begin{lstlisting}[style=fig]
# common/specs.py (abridged)
class ModelSpec(BaseModel):
    hidden_size: PositiveInt
    num_heads: PositiveInt
    dropout: Dropout  # Field(ge=0, lt=1)

    @model_validator(mode="after")
    def heads_divide_hidden(self): ...

# libraries/gin/child.py (abridged)
@gin.config.register_finalize_hook
def validate(config):
    names = ModelSpec.model_fields
    query = gin.query_parameter
    ModelSpec(**{name: query(f"Model.{name}")
                 for name in names})
\end{lstlisting}
\end{minipage}\end{lrbox}%
\sbox{\panelB}{\setlength{\fboxsep}{4pt}\colorbox{codebg}{\usebox{\figcomp}}}%
\sbox{\figreg}{\setlength{\fboxsep}{4pt}\colorbox{codebg}{\usebox{\figconfig}}}%
\sbox{\figdep}{\scriptsize\renewcommand{\arraystretch}{1}%
  \begin{tabular*}{\wd\figreg}{@{\extracolsep{\fill}}ll@{}}
  \multicolumn{2}{@{}l}{\itshape Declarations checked before construction}\\\midrule
  \cmn{} & types, ranges, and condition \\
  Hydra (structured) & types \\
  Confection & typed function signatures \\
  jsonargparse & component type hints \\
  Fiddle & parameter names \\
  Hydra (YAML), Gin & no value checks \\
  \end{tabular*}}%
\sbox{\panelA}{\vbox to \dimexpr\ht\panelB+\dp\panelB+4pt\relax{%
  \hbox to 6.85cm{\hfil\usebox{\figreg}\hfil}\vfill
  \hbox to 6.85cm{\hfil\usebox{\figdep}\hfil}\kern0pt}}%
\setrowheight{\panelA}{\panelB}%
\sbox{\panelA}{\figpanel{a}{Plain setup}{7.1cm}{\panelA}}%
\sbox{\panelB}{\figpanel{b}{Hooks setup}{7.05cm}{\panelB}}%
\begin{tikzpicture}
  \node[figcard] (A) at (0,0) {\usebox{\panelA}};
  \node[figcard] (B) at ($(A.north east)+(0.3,0)$) {\usebox{\panelB}};
\end{tikzpicture}
\caption{The two setups of Table~\ref{tab:errors} on the model component, abridged: (a) in both setups, every library configures the shared components, which validate nothing, and the plain setup uses only the declarations of its library; (b) the hooks setup also checks the ranges and the \texttt{heads\_divide\_hidden} condition in a validation hook, here the finalize hook of Gin.}
\label{fig:setups}
\end{figure}

In each setup, we inject seven configuration errors into every implementation (Table~\ref{tab:errors}).
Three concern values: a wrong type, an out-of-range value, and a violated condition, namely a hidden size that the number of heads does not divide.
Two are unknown parameters, one of the model and one of the extending configuration, and the last two are an unresolved reference to the model and a misspelled component path.
Each error is written as the edit a user would make to the configuration source of an implementation.
Each case runs in a fresh copy of the implementation and a fresh process, after checking that the unmodified implementation runs to completion.
For each case, we record the first stage that does not complete.
The stages are loading and resolution, in which the configuration is parsed and resolved without constructing any component, construction of the components, and execution of the task.
An error is not detected when the task completes with the wrong configuration.

An additional error, a dropout of 1.5 among the alternative values of a sweep, applies only to the implementations that run a sweep, namely those of \cmn{}, Hydra, and Fiddle.
\cmn{} rejects the derived task key while loading, with the range error of its model configuration as reason, and runs the valid combination.
In the plain setup, Hydra and Fiddle complete both runs without detecting the error.
In the hooks setup, Hydra (structured) completes the first run and rejects the second while loading.
Indeed, a multirun composes every combination before its first run, which checks names and types, but runs \texttt{\_\_post\_init\_\_} only within each run.
Fiddle applies its hook to every combination before the first run, but the exception of the hook stops the program, so the valid combination does not run.

The repository also contains a third setup without hooks, in which the shared components themselves annotate the ranges in their signatures and validate the ranges and the condition in their constructors.
Every implementation then detects every error, but the errors in ranges and conditions fail only at construction, except in \cmn{} and, for ranges, in jsonargparse, which reads them from the signatures.

\subsection{Reuse across Projects}
\label{app:reuse}

To compare how a study reuses external configurations, we define two external projects and a study that uses the model of each.
Both projects offer a model configuration with the same name, which declares a default value and one alternative value for both the number of heads and the dropout rate.
The study declares only tasks with a number of epochs, one per external model, and refers to these models in the idiom of each library (Table~\ref{tab:reuse}).

\begin{table}[ht]
\centering\footnotesize
\setlength{\tabcolsep}{4pt}
\begin{tabular}{@{}>{\raggedright\arraybackslash}p{1.9cm}>{\raggedright\arraybackslash}p{4.3cm}>{\raggedright\arraybackslash}p{3.7cm}>{\raggedright\arraybackslash}p{4.4cm}@{}}
\toprule
Library & Reference to an external configuration & Two projects with the same name & Alternative values of the external project \\
\midrule
\cmn{} (ours) & Registration key; the directory of the project is passed to \texttt{Registry.build} & Distinguished by the namespace of the key & Derived from the key; invalid combinations are rejected with their reason \\
\addlinespace
Hydra & Name of a file in a config group; the project is added to the config search path & The first project on the search path is used & In a separate sweep file, which the study selects and which fixes the position of the model in its configuration \\
\addlinespace
Gin & Included file and name of a configurable & Distinguished by the module of the configurable & Left to user code \\
\addlinespace
Fiddle & Imported function returning an \texttt{fdl.Config} & Distinguished by the module of the function & In a sweep function, whose parameter paths the study rewrites for its own configuration \\
\addlinespace
jsonargparse & Path of a file & Distinguished by the path & Left to user code \\
\addlinespace
Confection & Name of a registered function & The function registered last is used & Left to user code \\
\bottomrule
\end{tabular}
\caption{How a study uses the model configurations of two external projects in the tested implementations. In every library except \cmn{}, the reference provides the values of one run.}
\label{tab:reuse}
\end{table}

In \cmn{}, each of the two tasks names the key of one model.
Resolution derives the four combinations of each model, rejects the two with six heads, and returns two valid keys for each task, although the study declares neither variants nor conditions.
In the other libraries, the reference provides the default values, and the study obtains the alternative values in another way.
Hydra composes a sweep file of the external project once the study selects it in its defaults list.
Since this file addresses the parameters by their position, such as \texttt{model.dropout}, composition fails when the study stores the model under another name.
Fiddle raises an error when the sweep function of the external project is applied to the configuration of the study, until the study prefixes each parameter with \texttt{model}.
Neither sweep excludes the combinations with six heads, since the condition is not part of these declarations.

In \cmn{}, a dependency names a registered key and receives all its variants, whereas it cannot name a derived key, such as the model with a dropout rate of 0.3.
A study that needs only this model selects it in one of two ways.
First, a condition of the study task can read the model, as in \texttt{self.model.dropout == 0.3}, so that only the task key tagged \texttt{model.dropout=0.3} is valid.
Since this condition also rejects the registered key of the task, which uses the default dropout rate, \texttt{cmn-check} reports that key as an error.
Second, the study can subclass the external configuration with 0.3 as default value and register it under a key of its own, which keeps the registered key of the task valid.

\subsection{Source Size}

The error benchmark records when each library detects an error, on one combination of values at a time.
To compare the source that each library needs for the same functionality, we further implement three pipelines of growing size with each library (Table~\ref{tab:effort}).
The small pipeline has the structure and the parameters of the one above, with two components besides the task, six parameters, two of which vary, and the condition \texttt{heads\_divide\_hidden}.
The medium pipeline adds a preprocessor, a postprocessor, and a metric, for a total of 17 parameters, 7 of which vary, and 3 conditions, two of which relate parameters of different components.
The large pipeline has 11 components besides the task, including a tokenizer, an optimizer, and a scheduler.
It has a total of 33 parameters, 8 of which vary, and 7 conditions, four of which relate parameters of different components.
Their configuration spaces hold 4, 128, and 256 combinations, of which 2, 32, and 64 are valid, respectively.

Every implementation (i) declares the default value and the alternative values of every parameter in its source, (ii) checks the type, range, and conditions of every combination before running any of them, and (iii) reports each invalid combination with a reason and runs each valid one.
Three rules fix the form of each implementation.
First, the library provides every part of this functionality that it supports, and Pydantic provides the rest.
Second, the source declares each parameter as few times as the library allows.
Third, each file is read once, and every combination is applied in memory.
In \cmn{}, variants, \texttt{Registry.build}, and the valid keys provide all three.
The Hydra (structured) implementation declares the type, default value, and range of each parameter in Pydantic dataclasses, which Hydra accepts as schemas.
It declares the alternative values as sweep parameters in its primary config, and converts every combination to objects before running any of them.
Gin, jsonargparse, and Confection offer neither alternative values nor conditions, and the sweep of Fiddle stops at the first invalid combination.
Their implementations therefore declare every parameter once in a Pydantic model, with its type, default value, range, and alternative values.
They check every combination against this model, and use the library to construct the components of the valid ones.
This form favors these libraries, since it moves the values out of their configuration files, where each parameter would be declared again.
We also include a baseline that uses Pydantic alone, namely the same models and loop without a configuration library.
We generate every implementation from a single specification of each pipeline, format it with \texttt{ruff format}, and run it.
A run passes only if it reports every invalid combination before the first run, and its runs cover exactly the valid combinations computed from the specification.

We count the lines of source of each implementation, excluding blank lines, comments, and the shared components.
We then apply six edits, F1 to F6 in Table~\ref{tab:effort}, to every pipeline and count the edit locations, namely the contiguous changed regions of each diff.
Unlike changed lines, edit locations do not depend on how the formatter wraps a statement.

\begin{table}[ht]
\centering\small
\setlength{\tabcolsep}{5pt}
\begin{tabular}{@{}lrrrcccccc@{}}
\toprule
& \multicolumn{3}{c}{Lines} & \multicolumn{6}{c}{Edit locations (files changed)} \\
\cmidrule(lr){2-4}\cmidrule(l){5-10}
Library & S & M & L & F1 & F2 & F3 & F4 & F5 & F6 \\
\midrule
\cmn{} (ours) & 29 & 57 & 105 & 1 (1) & 1 (1) & 1 (1) & 1 (1) & 1 (1) & 2 (1) \\
Hydra (structured) & 62 & 97 & 152 & 1 (1) & 1 (1) & 2 (2) & 1 (1) & 1 (1) & 3 (2) \\
Gin & 56 & 80 & 122 & 1 (1) & 1 (1) & 1 (1) & 1 (1) & 1 (1) & 2 (1) \\
Fiddle & 49 & 73 & 115 & 1 (1) & 1 (1) & 1 (1) & 1 (1) & 1 (1) & 2 (1) \\
jsonargparse & 54 & 78 & 120 & 1 (1) & 1 (1) & 1 (1) & 1 (1) & 1 (1) & 2 (1) \\
Confection & 57 & 81 & 123 & 1 (1) & 1 (1) & 1 (1) & 1 (1) & 1 (1) & 2 (1) \\
\midrule
Pydantic alone & 48 & 72 & 114 & 1 (1) & 1 (1) & 1 (1) & 1 (1) & 1 (1) & 2 (1) \\
\bottomrule
\end{tabular}
\caption{Source of the implementations that declare alternative values, check every combination before the first run, and run the valid ones, on the small (S), medium (M), and large (L) pipelines.
Lines exclude blank lines, comments, and the shared components.
Edit locations and files changed are equal on the three pipelines: F1 adds an alternative value to a varying parameter, F2 alternative values to a fixed parameter, F3 a parameter with a range and alternative values, F4 a condition within a component, F5 a condition across components, and F6 a component with a varying parameter and a condition.}
\label{tab:effort}
\end{table}

\cmn{} requires the fewest lines of source on every pipeline, with 29, 57, and 105 lines, against 48, 72, and 114 for Pydantic alone, the second shortest implementation.
However, the difference decreases with the size of the pipeline.
From the small to the large pipeline, the source grows by 76 lines with \cmn{}, by 90 with Hydra (structured), and by 66 with every other implementation.
Indeed, the loop over the combinations is written once, whereas each \cmn{} configuration adds a registration and declares its conditions over more lines.
A pipeline larger than ours might thus require less source with Pydantic alone.
Adding an alternative value takes one location in every implementation (F1 and F2).
A new parameter takes one location (F3) and a new component two locations of one file (F6), except in Hydra, whose sweep parameters are declared in a second file.
Declaring each parameter once is therefore not specific to \cmn{}, although it requires a Pydantic layer in the other libraries.
A condition takes one location in every implementation (F4 and F5).
Still, a condition within a component adds three lines in \cmn{}, namely a decorated method, against one assertion in the others.

We acknowledge three limits of this comparison.
First, the author of \cmn{} wrote the specification, the generator, and the edits, and other forms of each implementation are possible.
Second, line counts depend on the formatter, which is why we report edit locations for the edits.
Lastly, the functionality excludes features that only some implementations have.
\cmn{} lacks command-line overrides and parallel launching, whereas Pydantic alone lacks keys that name each combination and refer to the configurations of other projects.

\subsection{Choosing a Library}
\label{app:choosing}

The previous benchmarks measure when each library detects an error, what a reference to an external configuration provides, and how much source each library needs, but not which library suits a project.
We therefore summarize what each library offers, what it leaves to the user, and when we recommend it (Table~\ref{tab:choosing}), based on its documentation, its source code, and our benchmarks.

\begin{table}[!htbp]
\centering\footnotesize
\setlength{\tabcolsep}{4pt}
\begin{tabular}{@{}>{\raggedright\arraybackslash}p{1.9cm}>{\raggedright\arraybackslash}p{4.3cm}>{\raggedright\arraybackslash}p{4.0cm}>{\raggedright\arraybackslash}p{4.1cm}@{}}
\toprule
Library & What it offers & What it leaves to the user & Recommended when \\
\midrule
\cmn{} (ours) & One declaration for the type, default value, range, description, and variants of a parameter; conditions within and across configurations; a check of every combination before the first run; keys to search and reuse configurations across projects; plain components & Command-line overrides, parallel launching, and run directories & A study compares many combinations of values constrained by conditions, or several projects share configurations \\
\addlinespace
Hydra & Composition of YAML files, command-line overrides, multirun with launcher plugins, and a run directory recording each configuration; types through dataclass schemas & Ranges and conditions, written in \texttt{\_\_post\_init\_\_} and run only when a configuration is converted to objects; checking the ranges and conditions of a whole sweep before its first run & Runs are launched in parallel or on a cluster, or users change configurations from the command line \\
\addlinespace
Gin & Bindings for the parameters of any registered function or class, in files that include one another; the operative configuration of a run as text & Types, ranges, and conditions, which finalize hooks can check; alternative values & Parameters are spread over many functions of an existing code base, and few of them constrain each other \\
\addlinespace
Fiddle & Configurations as editable Python objects, whose argument names are checked at creation; plain components; command-line overrides and sweep flags & Ranges and conditions, which a function applied to every configuration of a sweep can check; types, whose checker is in a private module & Python code builds and modifies one configuration at a time, or sweeps are large and rarely constrained \\
\addlinespace
jsonargparse & A command-line interface derived from signatures, with types, ranges expressed as types, and descriptions read from docstrings with an optional dependency; plain components & Conditions, which argument links can check; alternative values & Each run is one command, and component signatures already declare types and ranges \\
\addlinespace
Confection & One file describing a nested pipeline of registered functions, whose argument types are checked without calling them; functions registered by other packages & Ranges and conditions, written in a separate Pydantic schema; alternative values & A pipeline is stored and shared as one file, and its components come from several packages \\
\bottomrule
\end{tabular}
\caption{Overview of the compared libraries and recommendations, for \cmn{} \cmnver{}, Hydra 1.3.8, Gin 0.5.0, Fiddle 0.3.1, jsonargparse 4.53.0, and Confection 1.3.4. The third column lists what a user adds to declare and check a set of configurations, or to launch and record its runs.}
\label{tab:choosing}
\end{table}

The libraries differ mainly in what a configuration describes.
In \cmn{}, a configuration declares the admissible values of its parameters, and thus a set of runs.
In the other libraries, a configuration holds the values of one run, and a set of runs is defined outside the declarations of its parameters.
Hydra offers sweep parameters and Fiddle sweep flags, whereas Gin, jsonargparse, and Confection leave it to user code.
Consequently, \cmn{} suits studies whose alternative values and conditions are known in advance, whereas a configuration per run suits values that are chosen one run at a time.

Fiddle is the closest library to \cmn{} in our comparison, since both configure components in Python and can check every combination of a sweep before the first run.
Both also detect an unknown parameter of an extending configuration and a misspelled component path while loading (Table~\ref{tab:errors}).
Fiddle imports every component to record the call to its constructor in an \texttt{fdl.Config}, whereas \cmn{} reads the source of the component.
In both, components need not import the library.
However, Fiddle offers no declaration for ranges and conditions, and its sweep stops at the first invalid combination instead of reporting all of them and running the others.
We therefore recommend Fiddle when configurations are built by code and rarely constrained, and \cmn{} when invalid combinations must be excluded before the first run.
Source size slightly favors \cmn{} and speed favors Fiddle: on the large pipeline, Fiddle with a Pydantic layer needs 115 lines against 105, whereas this layer checks 4,096 combinations in 0.2\,s against 1.8\,s (Appendix~\ref{app:cost}).

The choice between \cmn{} and the remaining libraries depends on the same question.
Hydra is preferable when launching matters more than checking a sweep in advance, since \cmn{} runs the selected keys one after another and offers no command-line overrides.
jsonargparse is preferable for a command-line program that performs one run, as it detects out-of-range values while loading when signatures declare them.
Gin and Confection are preferable when configurations must be text files, since \cmn{} configurations are Python classes.
However, none of these libraries checks the ranges and conditions of every combination of a sweep before the first run without additional code.

A study that needs only this check can also use Pydantic alone, which needs more source than \cmn{} on all three pipelines but checks the combinations faster.
\cmn{} is preferable when combinations must be named, searched, and constructed later by their key, or when configurations depend on those of other projects.
It is also preferable when a project is checked and run from the command line.
Lastly, ConfigSpace~\citep{lindauer2019boah} is preferable when an optimizer samples the values, since it declares ranges, forbidden combinations, and parameters that are active only for some values of others.
We do not include it in the benchmarks, since it constructs no components.

These recommendations reflect the tested versions and the judgment of the author of \cmn{}, and they do not consider the size of each user community.

\section{Usage Examples}
\label{app:usage}

The example of Figure~\ref{fig:overview} consists of a project named \texttt{showcase}, in which a task uses a data loader and a model, and a second project named \texttt{study}, which uses the same data loader and model in a task of its own.
Code snippets omit import statements unless they matter to the example.

\subsection{Configurations and Components}

Code Snippet~\ref{lst:pipeline} declares the three configurations of the showcase project and registers each of them with the \texttt{register\_class} decorator, which binds the configuration and the import path of its component to a key.
The namespace is a module-level constant, since \texttt{Registry.build} reads namespaces from the source without executing it (Appendix~\ref{app:project}).
The model configuration declares variants for the number of attention heads and the dropout rate, and the condition \texttt{heads\_divide\_hidden}.
The task configuration declares its dependencies through two parameters holding keys.
Its registration sets \texttt{build\_dependencies}, so the task receives them constructed, and \texttt{run\_method}, which makes the task executable by \texttt{cmn-run}.

\codesnippet[firstline=4, caption={\nolinkurl{showcase/configurations/pipeline.py}: typed configurations, dependencies, variants, and a condition.}, label=lst:pipeline]{listings/projects/showcase/configurations/pipeline.py}

The three components are plain classes, and the task receives the data loader and the model as objects (Code Snippet~\ref{lst:components}).

\codesnippet[caption={\nolinkurl{showcase/components.py}: three plain components, of which the task receives the other two.}, label=lst:components]{listings/projects/showcase/components.py}

\subsection{Project Reuse}

The \texttt{study} project declares a task that uses the data loader and the model of the showcase project by naming their keys (Code Snippet~\ref{lst:study}).
It imports nothing from the showcase project, and declares only the parameter that it adds, namely the number of epochs.
Since its registration references keys in the \texttt{showcase} namespace, building the study also runs the registrations of the showcase project.
A project can also change the parameters of an external configuration, by importing its class and registering a subclass under a key of its own.

\codesnippet[caption={\nolinkurl{study/configurations/tasks.py}: a study task that uses two configurations of the showcase project through their keys.}, label=lst:study]{listings/projects/study/configurations/tasks.py}

\subsection{Resolution and Selection}

\texttt{Registry.build} receives the study as main project and the showcase project as external project (Code Snippet~\ref{lst:build}).
Resolution yields 7 valid and 6 invalid keys: every rejected key involves a six-head model, and its rejection reason names the violated condition \texttt{heads\_divide\_hidden}.
The component of a valid derived task key is then constructed from the name, tags, and namespace of the key.

\codesnippet[firstline=5, caption={\nolinkurl{build.py}: resolving the study with the showcase project as external project, and constructing the component of a derived task key.}, label=lst:build]{listings/projects/build.py}

\subsection{Command-Line Workflow}

The same workflow runs without Python code (Code Snippet~\ref{lst:cli}), where \texttt{-ext} names a JSON file listing the external projects, here \texttt{["showcase"]}.

\noindent\begin{minipage}{\linewidth}
\begin{lstlisting}[style=shell, caption={Checking, resolving, running, and scripting the study from the folder containing both projects.}, label=lst:cli]
cmn-check -dir study -ext external.json --deep   # keys, bindings, signatures
cmn-build -dir study -ext external.json          # writes registrations/*.json
cmn-run -dir study -ext external.json            # select and run keys
cmn-generate -dir study -ext external.json -name run_study  # write a script
\end{lstlisting}
\end{minipage}

\subsection{Single-File Example}

The smallest complete example fits in a single file (Code Snippet~\ref{lst:quickstart}).

\codesnippet[
  caption={A plain component, its configuration, and its registration in a single file. Without a project to scan, the script registers its configuration directly and resolves it with \texttt{Registry.dag\_resolution}, which yields two valid model keys, one per dropout value.},
  label=lst:quickstart]{listings/quickstart.py}

\section{Project Organization and Loading}
\label{app:project}

A configuration is registered in one of four ways (Code Snippet~\ref{lst:registration}): (i) \texttt{register\_class} on a configuration class; (ii) \texttt{register\_method} on a \texttt{default} class method that returns the configuration; (iii) a call to \texttt{Registry.register\_configuration} inside a function decorated with \texttt{register}; or (iv) a direct call of that method in a script, as in Code Snippet~\ref{lst:quickstart}.
\texttt{Registry.build} executes the first three when it runs the scripts of a \texttt{configurations} folder.
A project creates its keys with \texttt{Namespace.key}, so that it writes each key once and passes it to each registration as \texttt{key}.
Passing \texttt{run\_method} marks a key as executable by \texttt{cmn-run} and \texttt{cmn-generate}, as for the trainers of Code Snippet~\ref{lst:parameters}.

\codesnippet[firstline=4, caption={\nolinkurl{training/configurations/encoders.py}: the three registration styles that \texttt{Registry.build} executes, with keys created from a namespace.}, label=lst:registration]{listings/training/configurations/encoders.py}

Within a configuration, \texttt{Param} accepts a description and a set of parameter tags (Code Snippet~\ref{lst:parameters}).
The description is stored in the Pydantic field of the parameter, and the tags in its metadata, read as \texttt{TrainerConfig.meta.epochs.tags}.
Parameter tags annotate a parameter and are distinct from the tags of a key.
A subclass that overrides only the default of a parameter keeps the description and the constraints declared by the nearest base class, as \texttt{LongTrainerConfig} does for \texttt{epochs}, whereas variants and tags must be declared again.
A constraint or a type of its own replaces all inherited constraints, and a constraint set to \texttt{None} removes them.
A dependency reaches a component in one of two forms.
By default, the component receives the key and constructs the dependency with \texttt{Registry.from\_key}, for instance when it computes an argument of the dependency first.
With \texttt{build\_dependencies}, set to \texttt{True} or to the names of some parameters, it receives the constructed dependency instead.
A parameter holding a key may also name the type of the component it constructs, as \texttt{RegistrationKey[Encoder]} or, without importing the component module, as \texttt{RegistrationKey["training.components.Encoder"]}.
Since this type parameter serves readers and static type checkers, \cmn{} does not resolve it at run time, and the run-time check is \texttt{Registry.from\_key(key, expected\_type=Encoder)}, which raises \texttt{TypeError} for a component of another class.
With postponed annotations, a type parameter naming a type that is undefined at run time raises \texttt{UnresolvedKeyTypeException}, whose message suggests the dotted form.

\codesnippet[firstline=5, caption={\nolinkurl{training/configurations/trainers.py}: parameter descriptions and tags, a typed key, and a subclass that keeps an inherited range and description.}, label=lst:parameters]{listings/training/configurations/trainers.py}

\begin{figure}[ht]
\centering
\sbox{\panelA}{\begin{tikzpicture}[
    mono/.style={font=\fontfamily{lmtt}\fontsize{6.5}{7.8}\selectfont, anchor=west, inner sep=1pt},
    scan/.style={mono, text=validc, font=\fontfamily{lmtt}\fontsize{6.5}{7.8}\selectfont\bfseries},
    skip/.style={mono, text=black!45},
    ann/.style={font=\scriptsize\itshape, text=black!65, anchor=west, inner sep=1pt},
  ]
  \foreach \d/\s/\t/\a [count=\i] in {
      0/mono/{projects/}/{},
      1/mono/build.py/{calls \texttt{Registry.build}},
      1/mono/{study/}/{main project},
      2/scan/{configurations/}/{scanned},
      3/mono/tasks.py/{},
      1/mono/{showcase/}/{external project},
      2/mono/\_\_init\_\_.py/{makes it a package},
      2/mono/components.py/{},
      2/scan/{configurations/}/{scanned},
      3/mono/pipeline.py/{},
      3/skip/{\_\_pycache\_\_/}/{skipped}} {
    \node[\s] (n\i) at (0.32*\d, -0.36*\i) {\t};
    \node[ann] at (2.7, -0.36*\i) {\a};
  }
\end{tikzpicture}}%
\sbox{\panelB}{\begin{tikzpicture}[
    stepcell/.style={cell=6.2cm, anchor=north west},
  ]
  \node[stepcell] (s1) at (0,0) {\figbadge{1}\hspace{4pt}Read the namespace declarations without executing the scripts: \texttt{study} in \texttt{tasks.py} and \texttt{showcase} in \texttt{pipeline.py}.};
  \node[stepcell] (s2) at ($(s1.south west)+(0,-0.25)$) {\figbadge{2}\hspace{4pt}Execute the scripts of the main project: \texttt{study/configurations/tasks.py}, which registers the study task.};
  \node[stepcell] (s3) at ($(s2.south west)+(0,-0.25)$) {\figbadge{3}\hspace{4pt}Execute the scripts of \texttt{showcase}, whose keys the study task references: \texttt{pipeline.py}, under the qualified name \texttt{showcase.configurations.pipeline}.};
\end{tikzpicture}}%
\setrowheight{\panelA}{\panelB}%
\sbox{\panelA}{\figpanel{a}{Scanned directories}{5.6cm}{\panelA}}%
\sbox{\panelB}{\figpanel{b}{Loading steps}{6.6cm}{\panelB}}%
\begin{tikzpicture}
  \node[figcard] (A) at (0,0) {\usebox{\panelA}};
  \node[figcard] (B) at ($(A.north east)+(0.3,0)$) {\usebox{\panelB}};
\end{tikzpicture}
\caption{Loading of the example of Figure~\ref{fig:overview} by Code Snippet~\ref{lst:build}: (a) \texttt{Registry.build} scans the folders named \texttt{configurations} of the main project \texttt{study} and of the external project \texttt{showcase}, skipping \texttt{\_\_pycache\_\_}, and (b) loads them in three steps.}
\label{fig:loading}
\end{figure}
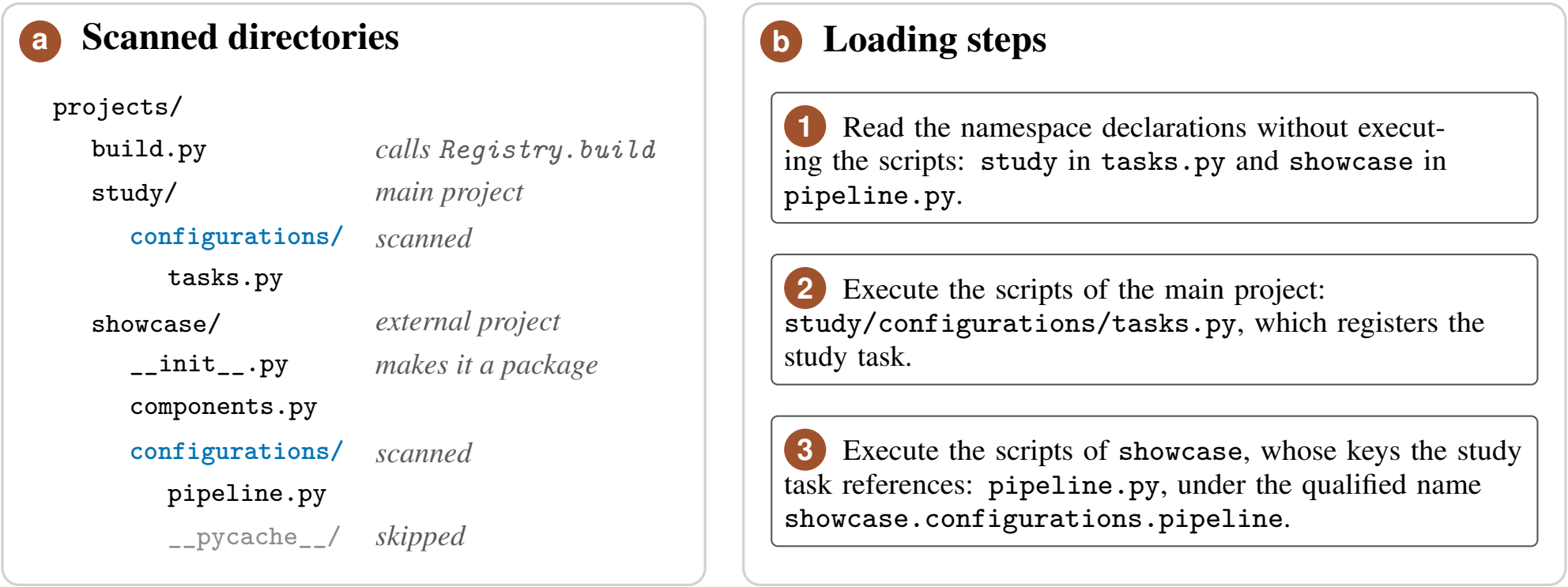

A project is loaded by \texttt{Registry.build}, called directly or through the \texttt{setup} decorator, which runs it for a given project and, when its module runs as \texttt{\_\_main\_\_}, calls the decorated function immediately.
\texttt{Registry.build} receives the directory of the main project and, optionally, the \texttt{external\_directories} of external projects, and recursively scans every folder named \texttt{configurations} below each of them (Figure~\ref{fig:loading}).
It first reads namespace declarations from these folders without executing them.
A namespace that another project references must therefore be a string literal or a module-level constant bound to one, and it must belong to a single project.
It then executes the scripts of the main project, and all those of an external project when a registration references a key in one of its namespaces.
Importing a configuration module of an external project, instead, runs only the registrations of that module.
An external project that is a Python package runs its scripts under their qualified module names, so that its packages do not shadow those of the main project.
Scanning skips hidden directories, \texttt{*.egg-info} directories, and the directories \texttt{build}, \texttt{dist}, \texttt{site-packages}, \texttt{dist-packages}, \texttt{node\_modules}, and \texttt{\_\_pycache\_\_}, which hold installed or generated copies of a project.

When a process calls \texttt{Registry.build} more than once, each call first removes the configuration modules and \texttt{sys.path} entries added by the previous call, so that the \texttt{configurations} folders of two projects do not share modules.
Other modules remain imported, so two projects resolved in the same process need components with distinct module names, and constructing a component whose module was imported from another project raises \texttt{ComponentModuleConflictException}.
A call that raises an exception restores the previous registry and its \texttt{sys.path} entries.

\section{Variants and Key Derivation}
\label{app:variants}

A parameter declares its variants with \texttt{Param(default, variants=[...])}, and the default must not appear among them (Code Snippet~\ref{lst:optimizers}).
A configuration whose parameters have $k_1, \dots, k_n$ variants yields $\prod_{i=1}^{n}(k_i + 1)$ keys, namely the registered key and one derived key per combination that differs from the defaults, and the registry validates each derived configuration as described in Appendix~\ref{app:checks}.
The optimizer configuration of Code Snippet~\ref{lst:optimizers} declares one variant for each of its two parameters and therefore yields four keys.

Each derived key keeps the name, tags, and namespace of the registered key, and adds one tag per parameter whose value differs from its default.
A parameter holding a key instead adds one tag per tag of that key.
For a string, integer, float, Boolean, \texttt{None}, or enumeration member, the tag has the form \texttt{<parameter>=<value>}, such as \texttt{lr=0.0001}.
For other values, including lists and dictionaries, the tag has the form \texttt{<parameter>=variant-$i$}, where $i$ is the position of the value among the declared variants, starting from one, such as \texttt{betas=variant-1}.
The \texttt{cmn-check} command prints the value behind each such index tag, shortened to 60 characters.
Since tags distinguish the derived keys, two combinations deriving the same key, for instance two variants with the same string form, stop resolution with \texttt{VariantKeyCollisionException}.

\codesnippet[firstline=5, caption={\nolinkurl{training/configurations/optimizers.py}: two parameters with one variant each, deriving a value tag and an index tag.}, label=lst:optimizers]{listings/training/configurations/optimizers.py}

Variants also propagate through dependencies (Code Snippet~\ref{lst:finetuners}).
A parameter holding one key inherits the derived keys of its dependency as variants, sorted by their string form, so the configuration derives one key per dependency key and prefixes each tag of the dependency with the parameter name, as in \texttt{optimizer.lr=0.0001}.
Figure~\ref{fig:overview}d shows this propagation for the study task, whose dependency belongs to another project.
Nested dependencies extend the prefix in the same way.
The key of a dependency must be registered, so a parameter cannot hold a derived key.
A parameter may also declare alternative keys explicitly, as \texttt{Param(SMALL, variants=[LARGE])}, which derives a key tagged \texttt{encoder.large} because \texttt{LARGE} carries the tag \texttt{large}.
Since only tags are inherited, alternative keys without distinct tags derive colliding keys and raise \texttt{VariantKeyCollisionException}.

A parameter holding a list of keys, or a dictionary from strings to keys, declares a dependency on each member, and each member is expanded and validated.
However, the derived keys of a member do not become variants of the parameter, which varies only through its declared variants, each replacing the whole container and tagged by index, such as \texttt{probes=variant-1}.
A default value that nests containers in containers raises \texttt{TypeError} when the configuration is registered.
The finetuner of Code Snippet~\ref{lst:finetuners} thus yields $4 \times 2 \times 2 = 16$ keys: four optimizer keys, two encoder keys, and two lists of probes.

\codesnippet[firstline=6, caption={\nolinkurl{training/configurations/finetuners.py}: variants inherited from a dependency, an alternative key, and a container with one declared variant.}, label=lst:finetuners]{listings/training/configurations/finetuners.py}

\section{Checks and Stages}
\label{app:checks}
\suppressfloats[t]

\begin{figure}[t]
\centering
\begin{tikzpicture}[
    stage/.style={draw=accent, thick, rounded corners=2pt, fill=accent!6, font=\scriptsize\bfseries,
      align=center, text width=2.6cm, inner sep=3pt, anchor=east},
    tool/.style={stage, draw=boxc, dashed, fill=white, font=\scriptsize},
    checks/.style={cell=10.2cm, anchor=north west},
    inv/.style={text=invalidc},
  ]
  \newcommand{\chk}[2]{\textbullet~#1: #2}
  \node[checks] (c1) at (0,0) {\chk{Parameter type that Pydantic cannot validate, such as a model class}{\texttt{UnsupportedFieldTypeException}, unless \texttt{arbitrary\_types\_allowed} is enabled}};
  \node[checks, below=0.22cm of c1.south west, anchor=north west] (c2) {\chk{Parameter type, range, and \texttt{Literal} values, also on assignment and \texttt{model\_copy} updates}{Pydantic \texttt{ValidationError}}\\
    \chk{Undeclared parameter}{\texttt{ValidationError} (\texttt{extra="forbid"})}\\
    \chk{Default value repeated among variants}{\texttt{ValidationError}}};
  \node[checks, below=0.22cm of c2.south west, anchor=north west] (c3) {\chk{Namespace declared by two projects, at the namespace scan}{\texttt{DuplicateNamespaceException}}\\
    \chk{Key in a namespace that no scanned project declares, at registration}{\texttt{NamespaceNotFoundException}}};
  \node[checks, below=0.22cm of c3.south west, anchor=north west] (c4) {\chk{Unresolved dependency keys}{all reported, with ranked suggestions}\\
    \chk{Tags differing only slightly, such as \texttt{tfidf} and \texttt{tf-idf}}{warning; failure with \texttt{--strict}}\\
    \chk{Component path and class name, read from source without importing}{error for a missing top-level package; warning for an unresolved module or an unbound class name}\\
    \chk{Registered key rejected during resolution}{error, with the reason}\\
    \chk{Constructor signature against configuration parameters, including missing ones, with \texttt{--deep}, which imports components}{error}};
  \node[checks, below=0.22cm of c4.south west, anchor=north west] (c5) {\chk{Dependency cycle}{\texttt{NotADAGException}}\\
    \chk{First unresolved dependency key}{\texttt{NotRegisteredException}}\\
    \chk{Two variant combinations deriving one key}{\texttt{VariantKeyCollisionException}}\\
    \chk{Named condition reading a dependency of a dependency}{\texttt{UnresolvedDependencyException}}\\
    {\color{invalidc}\chk{Pydantic validator on a derived configuration}{invalid key, with the validation error as reason}}\\
    {\color{invalidc}\chk{Named condition, on a copy with direct dependencies resolved}{invalid key, naming the failed condition}}\\
    {\color{invalidc}\chk{Component that does not exist or does not accept a parameter, read from source and confirmed by importing it}{invalid key}}\\
    {\color{invalidc}\chk{Dependency listed in \texttt{build\_dependencies} but not bound to a component}{invalid key}}};
  \node[checks, below=0.22cm of c5.south west, anchor=north west] (c6) {\chk{Value that cannot be pickled}{\texttt{UnserializableRuntimeException}, naming key and parameter}};
  \node[checks, below=0.22cm of c6.south west, anchor=north west] (c7) {\chk{Unregistered or unbound key}{\texttt{NotRegisteredException} with suggestions, or \texttt{NotBoundException}}\\
    \chk{Component module imported from another project}{\texttt{ComponentModuleConflictException}}\\
    \chk{Component of another class than \texttt{expected\_type}}{\texttt{TypeError}}};
  \foreach \i/\s/\t in {1/stage/Class definition, 2/stage/Configuration construction, 3/stage/Registry loading,
      4/tool/\texttt{cmn-check}, 5/stage/Resolution, 6/tool/{\texttt{Registry.}\\\texttt{freeze\_runtime}}, 7/stage/Component construction} {
    \node[\s] (s\i) at ($(c\i.west)+(-0.45,0)$) {\t};
  }
\end{tikzpicture}
\caption{Checks performed by \cmn{} \cmnver{} at each stage, with their outcomes. Stages are listed in order, and dashed boxes mark optional tools, run after registry loading and after resolution. \texttt{cmn-check} checks component paths and signatures after resolution. Red outcomes mark a key invalid without stopping resolution. An exception raised while a script executes reaches the caller of \texttt{Registry.build} as a \texttt{RuntimeError} with the same message.}
\label{fig:checks}
\end{figure}
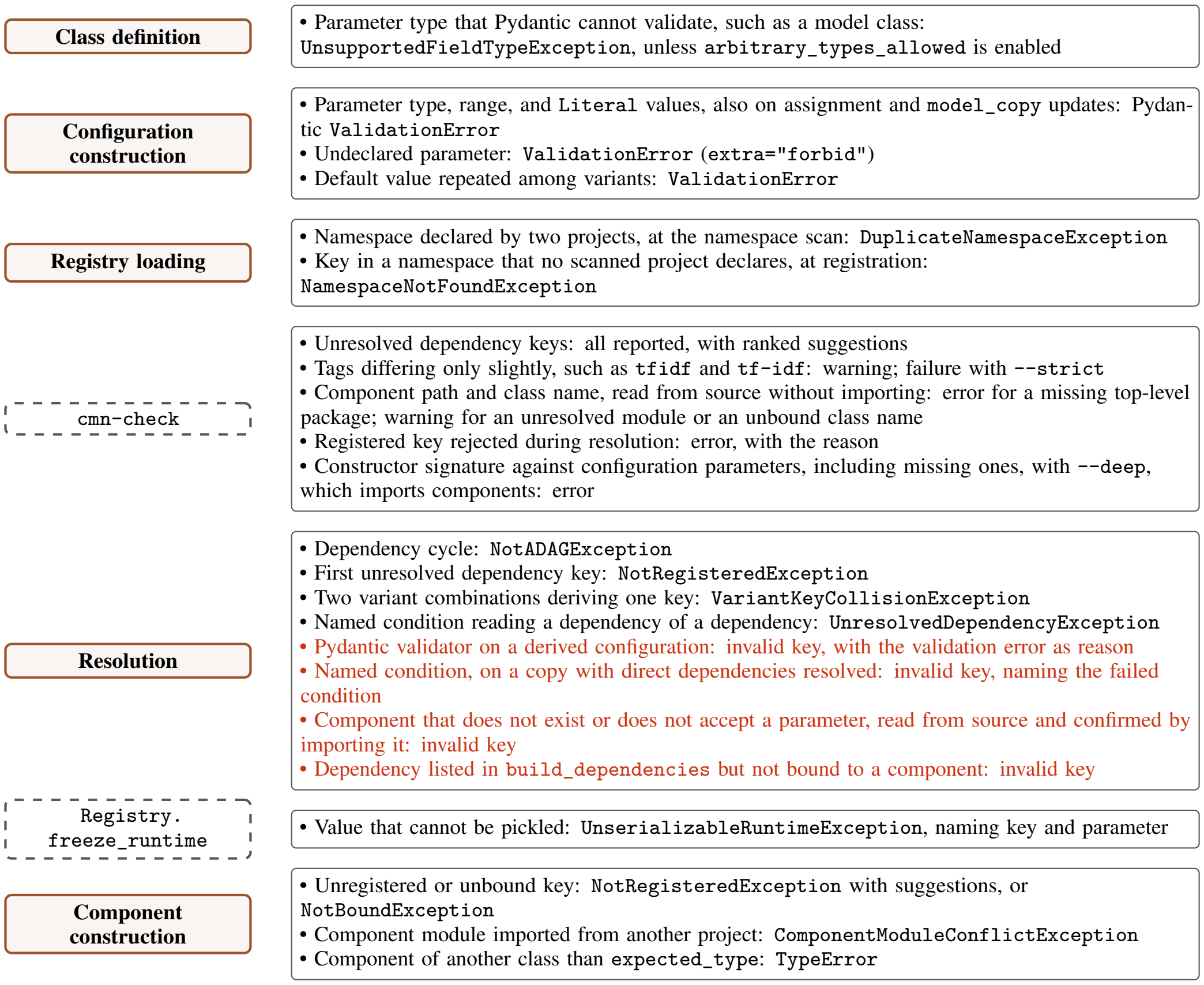

\cmn{} checks a project at five stages: class definition, configuration construction, registry loading, resolution, and component construction.
\texttt{cmn-check} and \texttt{Registry.freeze\_runtime} add checks outside these stages.
Figure~\ref{fig:checks} places each check at its stage, with its outcome, following the source of release \cmnver{} and its reference documentation.

The stage of a check determines whether a failure stops \texttt{Registry.build} or only invalidates a key.
Since a Pydantic validator runs whenever a configuration is constructed or updated, a registered configuration that violates one stops \texttt{Registry.build}.
During resolution, each derived configuration is created by \texttt{model\_copy} with the values of its combination, and a validation failure marks its derived key invalid without stopping resolution.
A combination that uses a rejected dependency key is instead rejected with the reason of that key, without further checks.

Resolution also checks that the component of each registration can be constructed from its configuration.
It locates the component and reads its constructor from source, following base classes defined in the same module.
When the source suggests that the component does not exist or does not accept a parameter of the configuration, \cmn{} imports the component, and rejects the key only if the import confirms the error.
A project without such errors is thus resolved without importing its components.
Two cases do not make a key invalid.
A constructor parameter missing from the configuration may be passed at construction, and a missing top-level package may be absent only from the current environment.
\texttt{cmn-check} reports the second case, and the first with \texttt{--deep}, which also checks constructors inherited from other modules.

Named conditions, in contrast, run only during resolution.
A named condition is a method decorated with \texttt{@condition} (Code Snippet~\ref{lst:pipeline}), or a callable added to one configuration with \texttt{add\_condition}, and it is not evaluated when the configuration is constructed.
Subclasses inherit the decorated conditions, and replace one by defining a method with the same name.
During resolution, \cmn{} copies each configuration, replaces its dependency keys with the configurations they name, and evaluates its conditions.
A condition can therefore read the values of a dependency through the parameter holding it, as in \texttt{self.child.width \% self.heads == 0}, where \texttt{child} holds the key of a dependency.
Only direct dependencies are replaced, so a condition that reads a dependency of a dependency stops \texttt{Registry.build} with \texttt{UnresolvedDependencyException}, and has to be declared on the configuration holding that key.
Since dependencies are checked first, a configuration whose dependency fails a condition is invalid as well.
The registered configuration keeps its keys.

Unresolved keys are reported differently by \texttt{Registry.build} and \texttt{cmn-check}.
\texttt{Registry.build} stops at the first unresolved key with \texttt{NotRegisteredException}, whose message lists similar registered keys and states which part of the key, among name, tags, and namespace, differs.
\texttt{cmn-check} reports unresolved keys after loading the project and before resolving it, and therefore reports all of them at once, together with the registrations referencing each key.

\section{Key Selection and Component Construction}
\label{app:selection}

After resolution, \texttt{Registry.retrieve\_keys} selects the valid keys matching every given filter: names, namespaces, a set of tags contained in the tags of the key, special tags such as the marker that \texttt{run\_method} adds, parameter values, and, with \texttt{untagged=True}, registrations declared without tags together with their derived keys.
\texttt{Registry.build} removes the keys rejected during resolution from the registry, so they are not returned.
For each key, the registry stores the value of every parameter that has variants, defaults included, so a search for a default value also returns the registered key.
A dotted name such as \texttt{model.dropout} reads the parameter \texttt{dropout} of the key held by the parameter \texttt{model}.
\texttt{Registry.retrieve\_variant\_values} returns the stored values of a key, and \texttt{Registry.retrieve\_user\_tags} returns its tags without those added by variant expansion.

A selected key is constructed with \texttt{Registry.from\_key} or \texttt{Registry.instantiate}, which accept keyword arguments that override configuration values for one construction.
Unlike configuration values, overrides are passed directly to the constructor without validation.
To record what was constructed, the component receives two attributes, \texttt{registration\_key} and \texttt{build\_args}, holding the key and the overrides, unless its attributes cannot be set, for instance because of \texttt{\_\_slots\_\_}.

Construction can also run in processes other than the one that resolved the registry.
\texttt{Registry.freeze\_runtime} reduces a resolved registry to a dictionary holding, for each valid key, the import path of its component, its run method, its resolved values, its variant values, and the tags added by variant expansion.
Every value must be picklable, and the first that is not raises \texttt{UnserializableRuntimeException}, naming the key and the parameter.
\texttt{Registry.install\_runtime} loads such a dictionary without scanning directories or executing registrations, after which \texttt{Registry.from\_key} constructs components and their dependencies from the keys of that dictionary, such as those returned by \texttt{Registry.retrieve\_keys}.
Launching and coordinating worker processes is left to the user.

To store or exchange keys as text, \cmn{} defines a string form and a JSON form.
The string form is \texttt{name=$\ldots$--tags=[$\ldots$]--namespace=$\ldots$}, with sorted tags and without the tags part when a key has none, and \texttt{RegistrationKey.from\_string} parses it back.
Names, tags, and namespaces must not contain \texttt{--}, which keeps the string form unambiguous, and a key without an explicit namespace belongs to the namespace \texttt{default}.
\texttt{RegistrationKey.to\_dict} and \texttt{from\_dict} give the JSON form, and \texttt{json\_default} serializes keys nested in other data through \texttt{json.dumps}.

Code Snippet~\ref{lst:select} continues Code Snippet~\ref{lst:build} with key selection, construction overrides, and a frozen runtime.

\codesnippet[firstline=5, caption={\nolinkurl{select.py}: selecting a derived task by a model value, recording overrides, and constructing components from a frozen runtime.}, label=lst:select]{listings/projects/select.py}

\section{Command-Line Reference}
\label{app:cli}

All commands accept \texttt{-dir}, the directory of the main project, defaulting to the working directory, and \texttt{-ext}, a JSON file listing the directories of external projects.
\texttt{cmn-run} and \texttt{cmn-generate} require the \texttt{cli} extra, which installs InquirerPy, whereas \texttt{cmn-check} and \texttt{cmn-build} run on the base installation.

\begin{description}
\item[\texttt{cmn-check}] Loads the project by executing its configuration scripts, reports unresolved keys and near-duplicate tags, then resolves the project, reports each registered key that resolution rejects, prints the value behind each index tag, and checks component bindings.
Rejected combinations of variants are only counted, since conditions are declared to exclude them.
Component paths are checked from source without importing components, while \texttt{--deep} imports components and also reports constructor parameters missing from the configuration.
With \texttt{--strict}, warnings about keys, such as near-duplicate tags, become failures, whereas warnings about component paths never fail the check.
Since the command exits with a nonzero status when it finds errors, it can gate a commit or a continuous integration job.
\item[\texttt{cmn-build}] Resolves the project and writes \nolinkurl{registrations/valid_keys.json} and \nolinkurl{registrations/invalid_keys.json} in the directory of the main project.
Each entry holds the name, namespace, and sorted tags of a key, and each invalid entry adds the reason for its rejection.
\item[\texttt{cmn-run}] Resolves the project, lets the user narrow the executable keys by namespace, name, and tags, asks for confirmation, and then, for each selected key in turn, logs its configuration, constructs its component, and calls its run method.
\item[\texttt{cmn-generate}] Offers the same selection and writes, under \texttt{-run-dir} and with the file name given by \texttt{-name}, a script that resolves the project again and runs the selected keys in order.
It asks before overwriting an existing file.
\end{description}

\section{Resolution Order and Cost}
\label{app:cost}

\begin{table}[t]
\centering\small
\begin{tabular}{@{}lrrrr@{}}
\toprule
Shape & Registrations & Dependency edges & Derived keys & Time (ms) \\
\midrule
Flat 250 & 250 & 0 & 0 & 11.4 \\
Flat 500 & 500 & 0 & 0 & 22.8 \\
Flat 1,000 & 1,000 & 0 & 0 & 46.1 \\
Flat 2,000 & 2,000 & 0 & 0 & 94.9 \\
\midrule
Chain 250 & 250 & 249 & 0 & 19.7 \\
Chain 500 & 500 & 499 & 0 & 39.6 \\
\midrule
Fan-out $100 \times 10$ & 110 & 1,000 & 0 & 26.0 \\
Fan-out $200 \times 10$ & 210 & 2,000 & 0 & 51.2 \\
Fan-out $400 \times 10$ & 410 & 4,000 & 0 & 104.6 \\
Fan-out $200 \times 20$ & 220 & 4,000 & 0 & 93.6 \\
\midrule
Variants $250 \times 4$ & 250 & 0 & 750 & 91.3 \\
Variants $500 \times 4$ & 500 & 0 & 1,500 & 184.3 \\
Variants $250 \times 8$ & 250 & 0 & 1,750 & 194.2 \\
\midrule
Sweep 250 & 2 & 1 & 498 & 78.6 \\
Sweep 500 & 2 & 1 & 998 & 210.0 \\
Sweep 1,000 & 2 & 1 & 1,998 & 629.4 \\
\bottomrule
\end{tabular}
\caption{Resolution time of synthetic registries with \cmn{} \cmnver{}, best of three runs. A chain makes each registration depend on the previous one; in fan-out $p \times c$, each of $p$ registrations depends on all of $c$ others; in variants $n \times e$, each of $n$ registrations derives $e - 1$ keys; and a sweep over $v$ values has one parameter with $v$ values and one configuration depending on it.}
\label{tab:scaling}

\vspace{12pt}
\centering\small
\begin{tabular}{@{}rrrrr@{}}
\toprule
$N$ & \cmn{} (ours) & Fiddle & Hydra (YAML) & Hydra (structured) \\
\midrule
10 & 13.6 & 2.6 & 401.1 & 458.0 \\
100 & 49.1 & 21.9 & 3,871.2 & 4,437.5 \\
1,000 & 775.3 & 218.6 & 38,675.4 & 44,750.2 \\
\bottomrule
\end{tabular}
\caption{Time in milliseconds to produce the $N$ pipeline configurations of a dropout sweep, and to validate their ranges and condition except in Hydra (YAML), median of five runs, each in a fresh process and excluding imports. Hydra times one \texttt{compose} call per value, followed for Hydra (structured) by \texttt{OmegaConf.to\_object}, and excludes launching the runs of a multirun.}
\label{tab:sweep}
\end{table}

Resolution expands keys in reverse topological order of the dependency graph, so every dependency is expanded before the configurations depending on it, regardless of the order of registration.
The test suite of \cmn{} verifies three consequences.
First, five registrations resolved in all 120 registration orders yield identical valid keys and numbers of expansions.
Second, a chain of 1,500 dependent configurations, registered in either order, resolves under the default Python recursion limit of 1,000.
Third, on graphs without variants, the expansion routine runs exactly once per registration plus once per dependency edge.
Each derived configuration is additionally copied, resolved, and validated, so the total work grows with the number of derived keys, given by the product in Appendix~\ref{app:variants}.
The test suite also verifies that doubling a sweep over one parameter multiplies the keys copied during its resolution by less than 2.1.

We measure the resolution time of synthetic registries of five shapes with \cmn{} \cmnver{} and Python 3.13 on one process of an Intel Core i9-10920X processor (Table~\ref{tab:scaling}).
These registrations are not bound to components, so their times exclude the check of components.
Doubling the registrations, the dependency edges, or the derived keys spread over many registrations about doubles the time.
Each registration costs about 0.05\,ms, and each derived key adds about 0.11\,ms, whereas the cost of a dependency edge varies with the shape of the graph.
A single parameter swept over many values grows faster, since every configuration derived from the swept one copies its list of values.

We compare this cost with Fiddle and Hydra on a sweep over one parameter (Table~\ref{tab:sweep}).
A sweep varies the dropout of the example pipeline of Appendix~\ref{app:frameworks} over $N$ values, so each library produces $N$ pipeline configurations.
We report the median of five runs, each in a fresh process and excluding imports.
For \cmn{}, the timed region is \texttt{Registry.build} on the project, which also validates ranges and conditions.
For Fiddle, it is the evaluation of the sweep flag, which creates every configuration and applies the validation hook of Appendix~\ref{app:frameworks} to each.
For Hydra, it is one \texttt{compose} call per value, followed for Hydra (structured) by \texttt{OmegaConf.to\_object}, which runs the range and condition checks of its schemas.
Each run of a multirun performs this work before construction.
The times of Hydra are thus a lower bound for a multirun, which composes each configuration twice and also launches the runs.
On the same processor, \cmn{} produces 1,000 configurations 50 times faster than Hydra (YAML) and 58 times faster than Hydra (structured), but 3.5 times slower than Fiddle.

\begin{table}[ht]
\centering\small
\begin{tabular}{@{}lrrrrrr@{}}
\toprule
& \multicolumn{1}{c}{Small} & \multicolumn{1}{c}{Medium} & \multicolumn{4}{c}{Large} \\
\cmidrule(lr){2-2}\cmidrule(lr){3-3}\cmidrule(l){4-7}
Library & 128 & 128 & 128 & 256 & 1,024 & 4,096 \\
\midrule
\cmn{} (ours) & 39 & 55 & 80 & 132 & 455 & 1,800 \\
Hydra (structured) & 300 & 538 & 677 & 1,290 & 4,756 & 18,796 \\
Pydantic alone & 3 & 5 & 7 & 13 & 49 & 193 \\
\bottomrule
\end{tabular}
\caption{Time in milliseconds to check every combination and report the invalid ones before the first run, for the implementations of Table~\ref{tab:effort}, median of five runs, each in a fresh process and excluding imports. The time of Pydantic alone also holds for the Gin, Fiddle, jsonargparse, and Confection implementations, which check combinations with the same code. Columns give the pipeline and its number of combinations, obtained by adding or removing alternative values.}
\label{tab:checkcost}
\end{table}

Lastly, we time the implementations of Appendix~\ref{app:frameworks} that check every combination before the first run (Table~\ref{tab:checkcost}).
The five runs execute at the same time, each on its own core.
We vary the pipeline with 128 combinations, and the number of combinations on the large pipeline.
On the large pipeline, the time of every implementation grows at most in proportion to the number of combinations.
The Pydantic models are the fastest in every case, and \cmn{} takes 9 to 15 times as long, since it also creates a configuration and a key for every combination.
According to a profile on the large pipeline, copying and validating the derived configurations takes about half of this time.
Still, 4,096 combinations take 1.8\,s with \cmn{}, which is short compared with the training runs that they configure.
Hydra (structured) takes 7.8 to 10.5 times as long as \cmn{}, although it composes its configuration only once.
These times characterize the implementations rather than the libraries alone.
In particular, the time of \cmn{} includes running the configuration scripts, whose Python sources the other implementations import before the timed region.

\end{document}